\documentclass[letterpaper]{article}
\usepackage{aaai2027}
\usepackage[hyphens]{url}
\usepackage{graphicx}
\usepackage{natbib}
\usepackage{caption}
\usepackage{booktabs}
\usepackage{amsmath}
\usepackage{amssymb}
\usepackage{multirow}
\usepackage{xcolor}

\title{Beyond Single-Agent Tricks: Harnessing Multi-Agent Synergy for Self-Supervised Collaborative 3D Object Detection}
\author{
    Junhao Xu\textsuperscript{\rm 1,2},
    Yanan Zhang\textsuperscript{\rm 3},
    Zhi Cai\textsuperscript{\rm 1,2},
    Xinzhu Ma\textsuperscript{\rm 2},
    Di Huang\textsuperscript{\rm 1,2,4}\corresponding
}
\affiliations{
    \textsuperscript{\rm 1}State Key Laboratory of Complex and Critical Software Environment, Beihang University, Beijing, China\\
    \textsuperscript{\rm 2}School of Computer Science and Engineering, Beihang University, Beijing, China\\
    \textsuperscript{\rm 3}School of Computer Science and Information Engineering, Hefei University of Technology, Hefei, China\\
    \textsuperscript{\rm 4}Zhejiang Industrial Big Data and Robot Intelligent System Key Laboratory,\\
    Hangzhou Innovation Institute, Beihang University, Hangzhou, China\\
    \{junhaoxu, caizhi97, xinzhuma, dhuang\}@buaa.edu.cn, yananzhang@hfut.edu.cn
}

\begin{document}
\maketitle

\begin{abstract}
Multi-agent collaborative perception significantly enhances autonomous driving safety, yet its deployment is hindered by the exorbitant cost of annotating synchronized multi-agent 3D data in the real world. Existing label-efficient approaches typically directly adapt single-agent techniques, failing to fully exploit the inherent synergy across agents. To bridge this gap, we propose BSAT, a novel self-supervised collaborative 3D detection framework that sufficiently activates the synergistic potential of multi-agents using only unlabeled data. Our core insight is to combine multiple collaboration paradigms for Progressive Pseudo-Label Generation (PPLG) and Robust Model Training (RMT). Specifically, in the PPLG stage, we first utilize late collaboration to maximize pseudo-label recall by merging multi-agent predictions, followed by an early collaboration module that refines localization and suppresses false positives under high information density. For RMT, a teacher-student paradigm is introduced to train an intermediate collaboration model, incorporating Agent-level and Point-level Dropout to enforce robust representation learning in redundant feature spaces. Extensive experiments on simulation (OPV2V, V2XSim) and real-world (V2V4Real) datasets demonstrate that BSAT significantly outperforms existing self-supervised methods, while even rivaling sparse-supervised and fully-supervised methods on some key metrics. The code will be released at \url{https://github.com/Xu2729/BSAT}.
\end{abstract}

\section{Introduction}
\label{sec:intro}
Multi-agent collaborative perception \cite{han2023collaborative} allows spatially proximal agents to exchange sensory information to enhance their perception capabilities, effectively addressing fundamental challenges in autonomous driving such as limited single-vehicle perception and susceptibility to environmental occlusion. A critical challenge in collaborative perception is how to efficiently fuse information from multiple agents to maximize perception accuracy, leading to the emergence of numerous representative methods \cite{li2021learning, xu2023cobevt}. Furthermore, recent research has focused on practical issues in collaborative perception, such as robustness to communication latency and localization errors \cite{lu2023robust, wei2024asynchrony, song2025traf}, inter-agent heterogeneity \cite{xiang2023hm, lu2024an, luo2024plug, xia2025one}, the trade-off between perception accuracy and communication bandwidth \cite{hu2022where2comm, yang2023what2comm, yang2024how2comm, yu2024flow}, and security against attacks \cite{hu2025cp}.

\begin{figure*}[t]
  \centering
  \includegraphics[width=0.32\textwidth]{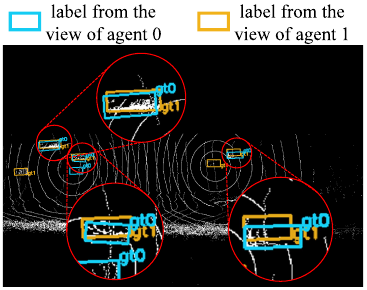}\hfill
  \includegraphics[width=0.66\textwidth]{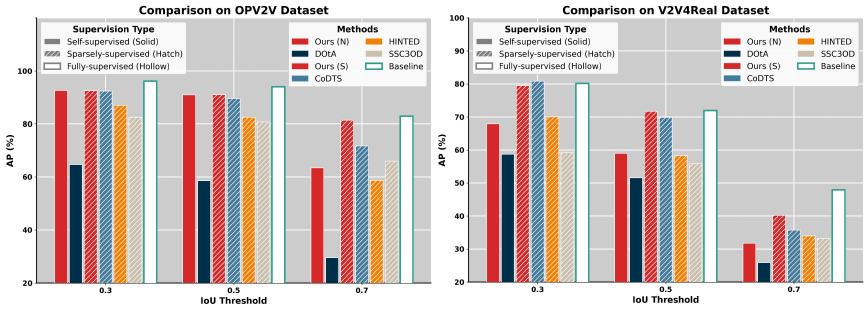}
  \caption{Left: separate multi-agent annotations and their spatial inconsistencies. Right: BSAT outperforms prior label-efficient methods and narrows the gap to full supervision (see \textbf{Benchmarks} for details).}
  \label{fig:intro}
\end{figure*}

However, most existing methods rely on extensive annotations, overlooking the high labeling cost introduced by multi-agent collaboration. As shown on the left of Fig.~\ref{fig:intro}, V2V4Real \cite{xu2023v2v4real} annotates each agent separately, multiplying per-frame effort and requiring consistent IDs and dimensions across overlapping views. Although simulator-generated labels avoid manual annotation, they suffer from a substantial real-world domain gap \cite{kong2023dusa, zhang2025selective}, limiting practical deployment.

Sparse-supervised methods \cite{han2023ssc3od, han2025codts} reduce annotation costs but still require redundant cross-agent labeling and may introduce inconsistencies across views. DOtA \cite{xia2025learning} further shows that shared inter-agent information enables self-supervised training, yet it largely adopts single-agent strategies and underuses multi-agent synergy, leaving a clear gap to sparse- and fully-supervised methods (right of Fig.~\ref{fig:intro}). Recent hybrid approaches \cite{xu2025cosdh, hao2025intermediate, chen2025cora} highlight the complementary strengths of different collaboration paradigms. This motivates coordinating late, early, and intermediate collaboration to better exploit multi-agent synergy under self-supervision, without the online costs of early fusion.

Based on these insights, we propose BSAT, a novel self-supervised collaborative 3D object detection framework. As illustrated in Fig. \ref{fig:framework}, it consists of two stages: Progressive Pseudo-Label Generation (PPLG) and Robust Model Training (RMT). In the PPLG stage, we first utilize sparse labels constructed from shared information between agents and apply GT-Sampling \cite{yan2018second} for data augmentation to train a single-agent detection model. During inference, we apply late collaboration to merge detection results from multiple agents to enhance pseudo-label recall. To further optimize pseudo-label quality, we employ early collaboration to merge raw data from multiple agents and train an early collaboration model using the high-recall pseudo-labels. The increased information density provided by early collaboration enables the generation of higher-quality pseudo-labels during inference. In the RMT stage, we utilize the previously generated pseudo-labels as supervision signals and introduce a teacher-student framework to train a practical intermediate collaboration 3D detection model. Besides, in the student branch, we apply the commonly used Point-level Dropout for data augmentation, and further propose Agent-level Dropout to collaboratively learn robust representations. All PPLG and RMT operations are performed offline; online deployment uses only the final intermediate-collaboration teacher model and therefore incurs no additional early-collaboration bandwidth or latency.
As shown in Fig. \ref{fig:intro}, experiments on simulation \cite{xu2022opv2v, li2022v2x} and real-world \cite{xu2023v2v4real} data establish a new self-supervised state of the art and approach supervised baselines on key metrics.

In summary, our contributions are as follows:
\begin{itemize}
    \item We propose BSAT, a novel self-supervised collaborative 3D object detection framework that activates the synergistic potential of multi-agents from unlabeled data alone.
    \item We introduce a multi-paradigm training strategy: PPLG combines late collaboration for high pseudo-label recall with early collaboration for label refinement, while RMT uses teacher–student learning to train a robust intermediate-collaboration model for deployment.
    \item Extensive experiments demonstrate that BSAT achieves a new SOTA for self-supervised collaborative 3D detection and significantly bridges the performance gap with sparse-supervised and fully-supervised methods.
\end{itemize}

\section{Related Work}
\label{sec:related}

\subsection{Collaborative Perception}
Collaborative perception extends the perception range and improves accuracy by sharing and fusing information across multiple agents. According to the shared information and fusion stage, existing architectures are categorized into early, late, and intermediate collaboration \cite{huang2023v2x}. Early and late collaboration are limited by high bandwidth costs and low accuracy ceilings, respectively, while intermediate collaboration offers a favorable accuracy--bandwidth trade-off through feature fusion. Early studies focused on effective feature fusion \cite{chen2019f, xu2022opv2v, xu2022v2x, wang2020v2vnet}, followed by efforts on communication efficiency \cite{hu2022where2comm, yang2024how2comm, hu2024communication, xu2025cosdh, yuan2025sparsealign}, robustness to latency and localization errors \cite{gu2023feaco, lu2023robust, wei2024asynchrony, song2025traf}, and heterogeneous collaboration \cite{xu2023mpda, lu2024an, luo2024plug, xia2025one}. However, most methods require costly dense annotations. Existing sparse-supervised \cite{han2023ssc3od, han2025codts} and unsupervised \cite{xia2025learning} approaches are largely confined to intermediate collaboration, leaving the complementary strengths of other paradigms underexplored. We exploit late and early collaboration during pseudo-label generation to improve recall and precision, thereby enabling a high-performance intermediate collaboration model.

\subsection{Label-Efficient 3D Object Detection}
Label-efficient 3D object detection reduces reliance on bounding-box annotations under semi-supervised, sparse-supervised, or unsupervised settings. Semi-supervised methods \cite{zhao2020sess, wang20213dioumatch, park2022detmatch, liu2023hierarchical, wu2024semi} assume that a small fraction of frames are fully annotated and typically exploit unlabeled data through teacher--student self-training. Sparse-supervised methods \cite{liu2022ss3d, xia2023coin, xia2024hinted} label only a few boxes per frame and iteratively mine reliable foreground and background instances. Unsupervised methods \cite{you2022learning, najibi2022motion, zhang2023towards, lentsch2024union, wu2024commonsense, baur2024liso} rely on physical priors and spatio-temporal consistency to generate and refine pseudo-boxes. In contrast to single-agent detection, label-efficient collaborative 3D detection remains underexplored \cite{han2023ssc3od, han2025codts, xia2025learning}. Existing methods often directly adapt single-agent techniques without fully exploiting multi-agent complementarity. We address this limitation by generating high-quality pseudo-labels through multi-agent collaboration and designing a robust teacher--student framework for collaborative scenarios.

\section{Method}
\label{sec:method}

\begin{figure*}[t]
  \centering
  \includegraphics[width=\textwidth]{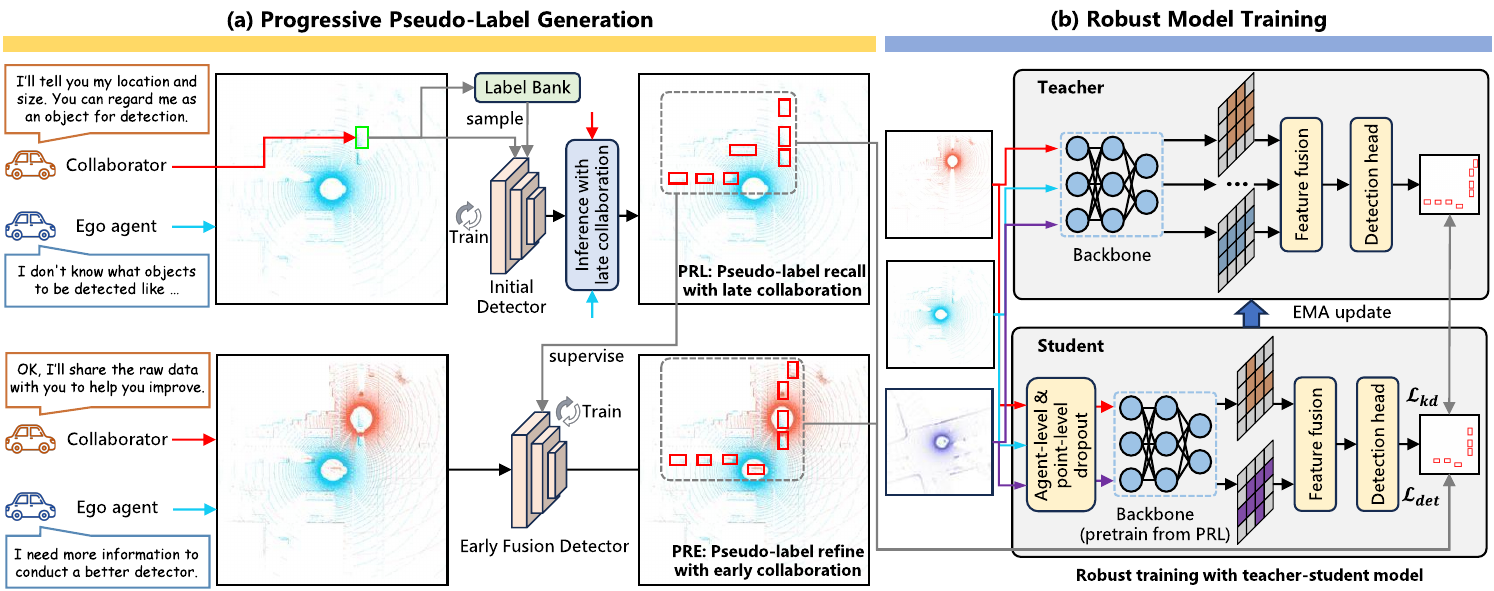}
  \caption{Overall framework of BSAT. PRL generates high-recall pseudo-labels by merging multi-agent detection results. PRE further optimizes pseudo-label quality by fusing raw multi-agent point clouds. Finally, a teacher-student model incorporating Agent-level and Point-level Dropout is employed to ensure robust training of the intermediate collaboration model.}
  \label{fig:framework}
\end{figure*}

\subsection{Framework Overview}
To leverage unlabeled collaborative data for self-supervised training of collaborative 3D object detection models, we propose the BSAT framework. As illustrated in Fig. \ref{fig:framework}, BSAT is structured into two main stages: PPLG and RMT. The former exploits the unique characteristics of multi-agent collaboration by synergizing different collaboration paradigms to generate high-quality pseudo-labels. The latter focuses on training a practical intermediate collaboration model tailored for real-world collaborative scenarios. 

In the PPLG stage, we first employ the Pseudo-label Recall with Late collaboration (PRL) module to thoroughly mine potential instances, ensuring sufficient recall. Subsequently, the Pseudo-label Refine with Early collaboration (PRE) module is introduced to optimize localization quality and suppress false-positive predictions, resulting in high-quality pseudo-labels characterized by both high recall and high precision. Finally, during the robust training stage, we adopt a teacher-student paradigm. To utilize the inherent information redundancy in multi-agent perception, we introduce Agent-level Dropout, together with the Point-level Dropout, to force the model to learn robust representations, thereby enhancing overall performance. Detailed designs are as follows.

\noindent
\subsection{Progressive Pseudo-Label Generation}
\subsubsection{Improving Pseudo-label Recall with Late Collaboration.}
In the initial stage, we follow the scheme of DOtA \cite{xia2025learning} by utilizing the internal shared information between multiple agents to generate sparse initial labels. Since the initial labels are extremely sparse, improving the recall of these pseudo-labels is the primary objective at first. We achieve this goal from both the \emph{training} and \emph{inference} perspectives.

\begin{figure*}[t]
  \centering
  \includegraphics[width=\textwidth]{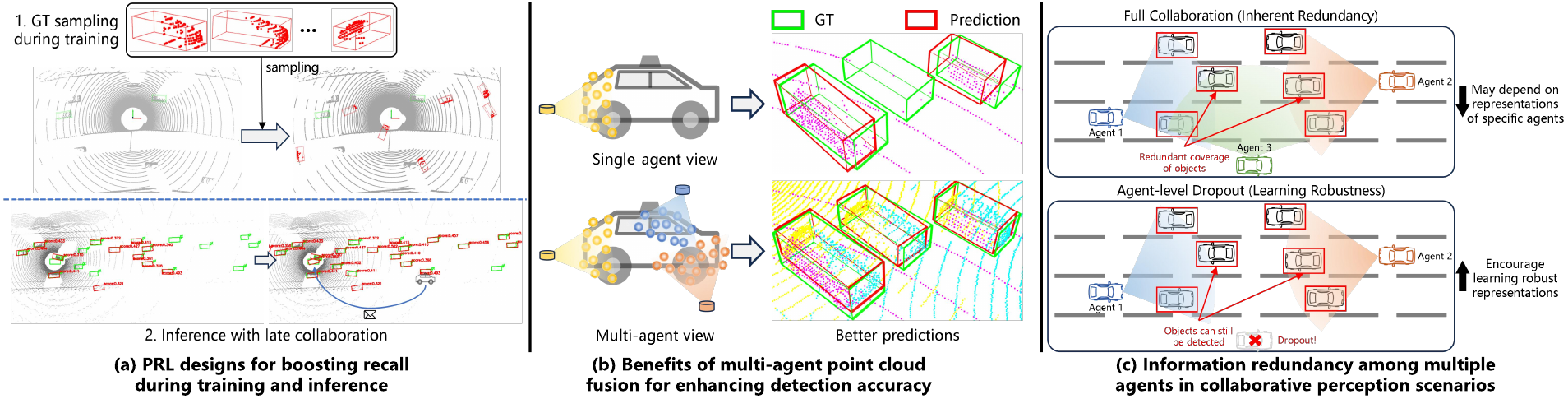}
  \caption{BSAT fully exploits multi-agent collaboration characteristics at different parts.}
  \label{fig:sub_module}
\end{figure*}

\noindent
{\it Training strategy.}
We utilize GT-Sampling \cite{yan2018second} to increase the foreground ratio by augmenting training data with sampled instances. For category prediction, we employ focal loss \cite{lin2017focal}:
\begin{align}
\mathcal{L}_{cls} = -{\alpha_t} (1-p_t)^\gamma \log(p_t).
\end{align}
More importantly, we increase the modulating coefficient $\gamma$ from the standard 2 to 5. This adjustment effectively suppresses the penalty on potentially correct but unannotated foreground objects inherent in sparse-label scenarios, thereby encouraging the model to mine latent instances and enhancing overall recall.

For model selection, unlike DOtA \cite{xia2025learning} and CoDTS \cite{han2025codts} which directly train an intermediate collaboration model, we first train a single-agent detector. This is primarily because: (i) Intermediate collaboration models fuse features from multiple agents and correspond to a global perspective, requiring more comprehensive annotations across multiple views during training, which makes them unsuitable for supervision with sparse labels; (ii) Intermediate collaboration involves complex feature fusion modules, making it harder to train than a single-agent detector, especially when initial supervisory signals are scarce; (iii) Single-agent detectors require fewer labels for supervision and possess a simpler architecture that is more tractable to train in initial scenarios with only sparse labels.

\noindent
{\it Inference strategy.} As shown in Fig.\ref{fig:sub_module}(a), we utilize late collaboration to further boost recall during inference. Specifically, for each agent $i$, given the trained single-agent detector $\Phi_s(\cdot)$, the process of generating high-recall pseudo-labels $\hat{y}_{PRL}$ in the PRL module can be formulated as:
\begin{align}
y_s^{(i)} &= \Phi_s(X_i), \\
y_l &= \text{NMS}(\{y_s^{(i)}\}_{i\in A}), \\
\hat{y}_{PRL} &= \{y_l^{(j)}\ |\ z_{l\_cls}^{(j)} > \sigma_{ll}, \ y_l^{(j)} \in y_l \},
\end{align}
where $X_i$ is the LiDAR point cloud input of agent $i$, $A$ denotes the set of agents, $y_s^{(i)}$ represents the single-agent predictions in the global coordinate system, $\text{NMS}(\cdot)$ denotes the Non-Maximum Suppression process \cite{neubeck2006efficient}, $z_{l\_cls}^{(j)}$ is the foreground classification score of an individual object, and $\sigma_{ll}$ is the confidence threshold. Unlike DOtA \cite{xia2025learning}, which generates a large number of predictions by simply lowering the confidence threshold to improve recall, our method fully leverages the characteristics of multi-agent collaboration to reduce low-quality false positive (FP) predictions while maintaining high recall. Furthermore, compared to CoSDH \cite{xu2025cosdh} which directly applies late collaboration during the inference phase, our offline use of late collaboration to generate pseudo-labels avoids additional communication and latency overhead during online inference.

\subsubsection{Refining Pseudo-label with Early Collaboration.}
Although the PRL module generates high-recall pseudo-labels, these labels still contain numerous FPs and exhibit suboptimal localization accuracy. Previous studies have demonstrated the advantages of early collaboration in perception accuracy \cite{yu2022dair, li2022v2x}. Although its enormous communication bandwidth requirements make it difficult to apply online, it is highly suitable for generating high-quality pseudo-labels offline. As shown in Fig.\ref{fig:sub_module}(b), LiDAR point clouds from a single-agent perspective are often sparse and only capture partial contours of an object. This sparsity leads to poor accuracy in localization and dimension regression and makes the detector prone to confusing foreground objects with backgrounds like trees or walls at long distances. In contrast, the point cloud after early collaboration is significantly denser. Since it incorporates data from multiple viewpoints, the object contours are clearer, providing a higher performance ceiling for the model.

Specifically, in the PRE module, we merge the LiDAR point clouds $X_i$ from each agent. Taking the concatenated point cloud $X_{e}=\{X_i\}_{i\in A}$ as input and the pseudo-labels $\hat{y}_{PRL}$ generated in the PRL module as supervision, we train an early collaboration 3D object detector $\Phi_{e}(\cdot)$. The inference output of this detector is $y_e=\Phi_e(X_e)$, and high-quality pseudo-labels are generated by filtering with a confidence threshold $\sigma_e$:
\begin{align}
\hat{y}_{PRE}=\{y_e^{(j)}\ |\ z_{e\_cls}^{(j)}>\sigma_{e}, \ y_e^{(j)} \in y_e \}.
\end{align}
DOtA's prior-based box refinement uses four scalar hyperparameters~\cite{xia2025learning}. PRE filters its predicted boxes with one confidence threshold ($\sigma_e=0.3$) across all three datasets.

\subsection{Robust Training for Intermediate Collaboration}

Intermediate collaboration offers significant flexibility and advantages in balancing perception accuracy and communication bandwidth \cite{hu2022where2comm}, ensuring robustness \cite{lu2023robust}, and generalizing across heterogeneous agents \cite{lu2024an}. It is widely considered the most practical collaborative perception scheme; thus, our final stage focuses on training an intermediate collaboration model. Considering that pseudo-labels generated in the PRL and PRE modules inevitably contain noise, directly using them for training could lead to noise amplification and potential training collapse. To decouple training objectives and mitigate the impact of noise, we adopt the teacher-student architecture commonly used in label-efficient 3D object detection \cite{han2025codts, xia2024hinted} to ensure stable training.

Regarding the teacher-student design, the student branch typically receives augmented point cloud data, including random point dropping, random scaling and rotation of objects, and global scene augmentation. However, due to the multi-agent nature of the task, performing random rotation and scaling of objects or scenes independently from each agent's local perspective leads to global inconsistency. This inconsistency is further exacerbated by pseudo-label noise when performing object-level rotation augmentation, making these standard 3D data augmentation methods inapplicable to collaborative perception scenarios. 

Nevertheless, we observe significant information redundancy in collaborative perception. As shown in Fig.\ref{fig:sub_module}(c), when the number of agents is high, their perception ranges overlap considerably, such that removing one agent can still yield satisfactory results. For instance, ablation results in V2XViT \cite{xu2022v2x} show that when the number of agents drops from 4 to 3, the AP@0.7 only decreases from 0.66 to 0.64. Based on this insight, we design Agent-level Dropout as a data augmentation technique for collaborative scenarios. Specifically, during training, each agent has a probability $p_a$ of being dropped from the collaboration, while all agents are retained during inference. Standard Dropout \cite{srivastava2014dropout} prevents reliance on specific neurons to reduce overfitting. Similarly, our Agent-level Dropout prevents the model from relying on specific agents, forcing it to learn robust representations and improving generalization. Following PointNet++~\cite{qi2017pointnetpp}, we apply Point-level Dropout by randomly removing a fraction between $0$ and $p_p$ of each agent's input points during training. For the training strategy, the first 5 epochs serve as a warm-up phase where only the student model is trained. Subsequently, the teacher model is initialized with the student's weights, and the teacher's parameters are dynamically updated using Exponential Moving Average (EMA) while incorporating a distillation loss.

As shown in Fig.\ref{fig:vis_label_score}, the overall quality of PRL pseudo-labels is lower than those from PRE, but they maintain a high ratio of True Positives (TP) under high confidence thresholds, providing valuable complementary information. Therefore, we merge PRE pseudo-labels with high-confidence PRL pseudo-labels to form the final pseudo-labels $\hat{y}$:
\begin{align}
y'_{PRL} &= \{\hat{y}_{PRL}^{(j)}\ |\ z_{PRL\_cls}^{(j)} > \sigma_{lh}, \ \hat{y}_{PRL}^{(j)} \in \hat{y}_{PRL} \}, \\
\hat{y} &= \text{NMS}(\{\hat{y}_{PRE}, y'_{PRL}\}).
\end{align}
Furthermore, since the backbone of the final intermediate collaboration model receives single-agent point cloud inputs similar to the PRL module, we initialize the backbone with weights from the PRL module. This leverages the results of previous stages and accelerates model convergence.

\subsection{Training Losses}

In the PPLG stage ({\it i.e.} PRL and PRE modules), the objective consists solely of detection losses. Following previous works \cite{xu2022opv2v, lu2023robust}, the detection loss is:
\begin{align}
\mathcal{L}_{det} = \alpha_1 \mathcal{L}_{cls} + \alpha_2 \mathcal{L}_{reg} + \alpha_3 \mathcal{L}_{dir},
\end{align}
where $\mathcal{L}_{cls}$ utilizes focal loss \cite{lin2017focal} for category classification, $\mathcal{L}_{reg}$ utilizes weighted smooth L1 loss for bounding box position and size regression, and $\mathcal{L}_{dir}$ employs weighted softmax classification loss for orientation classification. $\alpha_i$ are the respective weight coefficients for each loss term.
In the RMT stage, we introduce a distillation loss, resulting in the following total loss:
\begin{align}
\mathcal{L}_{total} &= \mathcal{L}_{det} + \alpha_4 \mathcal{L}_{kd}, \\
\mathcal{L}_{kd} &= D_{KL}\big(\sigma(\mathbf{Z}_{T}^{cls}) \parallel
\sigma(\mathbf{Z}_{S}^{cls})\big) \notag\\
&\quad + D_{KL}\big(\sigma(\mathbf{Z}_{T}^{reg}) \parallel
\sigma(\mathbf{Z}_{S}^{reg})\big),
\end{align}
where $\mathcal{L}_{kd}$ is the knowledge distillation loss, $D_{KL}(\cdot \parallel \cdot)$ denotes the Kullback-Leibler (KL) divergence, and $\sigma(\cdot)$ represents the Softmax function applied along the channel dimension. $\mathbf{Z}_{T}^{cls}$ and $\mathbf{Z}_{S}^{cls}$ are the dense classification prediction logits from the teacher and student models, respectively, while $\mathbf{Z}_{T}^{reg}$ and $\mathbf{Z}_{S}^{reg}$ represent their dense regression logits. Through this distillation loss, the student model not only learns fundamental detection information from the hard labels but also captures the implicit soft-label knowledge within the teacher's output distribution, thereby enhancing detection robustness in noisy collaboration scenarios.

\section{Experiments}
\label{sec:exp}

\subsection{Experimental Settings}

\begin{table*}[t]
\centering
{\small
\setlength{\tabcolsep}{5pt}
\begin{tabular}{ccc|ccc|ccc|ccc}
\toprule

& & & \multicolumn{3}{c|}{OPV2V} & \multicolumn{3}{c|}{V2XSim} & \multicolumn{3}{c}{V2V4Real} \\ Fusion & Method & Label & AP@0.3 & AP@0.5 & AP@0.7 & AP@0.3 & AP@0.5 & AP@0.7 & AP@0.3 & AP@0.5 & AP@0.7 \\ \midrule \multirow{7}{*}{FCooper} & Fully sup. & F & 94.15 & 88.27 & 71.05 & 81.82 & 74.06 & 59.91 & 81.36 & 72.31 & 42.14 \\
& SSC3OD & S & 83.94 & 77.89 & 54.79 & 69.12 & 59.46 & 46.25 & 59.65 & 56.05 & 33.27 \\ & HINTED & S & 86.47 & 78.89 & 52.76 & 71.98 & 62.35 & 43.52 & 72.34 & 60.48 & 35.96 \\ & CoDTS & S & 90.10 & 82.27 & 59.24 & 75.20 & 66.08 & 51.70 & \textbf{81.66} & 71.90 & \textbf{41.53} \\ & Ours & S & \textbf{91.29} & \textbf{87.16} & \textbf{71.45} & \textbf{80.95} & \textbf{72.92} & \textbf{58.32} & 81.60 & \textbf{72.26} & 39.72 \\ & DOtA & N & 61.49 & 56.86 & 28.37 & 60.92 & 54.83 & 37.88 & 61.06 & 52.37 & 27.32 \\ & Ours & N & \textbf{89.71} & \textbf{84.28} & \textbf{51.88} & \textbf{76.90} & \textbf{69.61} & \textbf{51.76} & \textbf{72.64} & \textbf{61.29} & \textbf{31.02} \\ 

\midrule \multirow{7}{*}{AttFuse} & Fully sup. & F & 96.20 & 94.02 & 82.88 & 88.80 & 85.74 & 72.88 & 80.18 & 71.97 & 47.92 \\ 
& SSC3OD & S & 82.50 & 80.72 & 65.97 & 73.10 & 68.96 & 55.43 & 59.17 & 55.82 & 33.22 \\ & HINTED & S & 87.04 & 82.53 & 58.67 & 73.02 & 68.42 & 52.76 & 70.04 & 58.29 & 33.96 \\ & CoDTS & S & 92.39 & 89.57 & 71.70 & 78.10 & 73.11 & 61.45 & \textbf{80.85} & 69.89 & 35.71 \\ & Ours & S & \textbf{92.54} & \textbf{91.03} & \textbf{81.36} & \textbf{86.61} & \textbf{82.28} & \textbf{67.70} & 79.49 & \textbf{71.72} & \textbf{40.21} \\ & DOtA & N & 64.68 & 58.57 & 29.61 & 64.07 & 57.28 & 39.69 & 58.72 & 51.58 & 25.86 \\ & Ours & N & \textbf{92.63} & \textbf{90.99} & \textbf{63.43} & \textbf{83.15} & \textbf{80.36} & \textbf{63.74} & \textbf{67.93} & \textbf{58.98} & \textbf{31.76} \\ 

\midrule \multirow{7}{*}{V2XViT} & Fully sup. & F & 97.50 & 95.69 & 86.12 & 90.70 & 88.88 & 78.87 & 76.30 & 67.58 & 41.63 \\ 
& SSC3OD & S & 87.82 & 85.69 & 71.92 & 86.39 & 84.80 & 71.98 & 55.86 & 47.23 & 24.48 \\ & HINTED & S & 89.67 & 84.59 & 71.24 & 84.22 & 80.68 & 67.41 & 72.26 & 57.45 & 26.88 \\ & CoDTS & S & \textbf{94.36} & 90.72 & 75.38 & 88.49 & 87.22 & 77.07 & \textbf{78.02} & 62.87 & 28.50 \\ & Ours & S & 94.06 & \textbf{93.34} & \textbf{86.31} & \textbf{89.58} & \textbf{89.12} & \textbf{81.15} & 77.90 & \textbf{68.51} & \textbf{32.28} \\ & DOtA & N & 68.83 & 61.05 & 31.89 & 66.87 & 61.43 & 43.50 & 58.09 & 49.88 & 22.61 \\ & Ours & N & \textbf{93.74} & \textbf{93.11} & \textbf{68.89} & \textbf{83.84} & \textbf{82.74} & \textbf{68.45} & \textbf{66.90} & \textbf{54.87} & \textbf{25.48} \\

\bottomrule
\end{tabular}}

\caption{Comparison across supervision settings and fusion schemes. F, S, and N denote fully supervised, sparse-supervised, and self-supervised training. Bold marks the best label-efficient result within each setting.}
\label{tab:main_res}
\end{table*}

\begin{table*}[!t]
\centering
{\small
\setlength{\tabcolsep}{6pt}
\begin{tabular}{c|cc|cc|cc}
\toprule
\multirow{3}{*}{Method}
& \multicolumn{2}{c|}{OPV2V}
& \multicolumn{2}{c|}{V2XSim}
& \multicolumn{2}{c}{V2V4Real} \\
\cline{2-7}
& Recall & Precision
& Recall & Precision
& Recall & Precision \\
& @0.3 / 0.5 / 0.7 & @0.3 / 0.5 / 0.7
& @0.3 / 0.5 / 0.7 & @0.3 / 0.5 / 0.7
& @0.3 / 0.5 / 0.7 & @0.3 / 0.5 / 0.7 \\
\midrule

DOtA
& 64.2 / 55.0 / 32.5
& 80.1 / 68.6 / 40.5
& 67.6 / 62.9 / 49.6
& 72.6 / 67.6 / 43.5
& 54.6 / 45.1 / 23.7
& 71.4 / 59.0 / 30.1 \\

Ours (PRL)
& 81.6 / 80.9 / 64.2
& 82.8 / 82.1 / 65.1
& 67.4 / 66.6 / 58.0
& 66.8 / 66.0 / 57.5
& 51.6 / 45.2 / 27.6
& 65.7 / 57.6 / 35.1 \\

Ours (PRE)
& 88.6 / 88.5 / 75.3
& 89.9 / 89.7 / 76.3
& 79.3 / 78.9 / 72.6
& 77.3 / 76.8 / \textbf{70.8}
& 57.1 / 51.8 / 33.3
& 77.1 / 69.9 / 45.0 \\

Ours
& \textbf{90.9 / 90.8 / 77.4}
& \textbf{90.1 / 90.0 / 76.7}
& \textbf{80.2 / 79.8 / 73.2}
& \textbf{77.6 / 77.2 / 70.8}
& \textbf{59.3 / 53.9 / 34.9}
& \textbf{78.2 / 71.1 / 46.0} \\

\bottomrule
\end{tabular}
}
\caption{Pseudo-label recall and precision of BSAT and DOtA.}
\label{tab:p_label}
\end{table*}

\textbf{Dataset and Evaluation Metrics.}
We evaluate BSAT on three large-scale collaborative perception datasets: \emph{OPV2V} \cite{xu2022opv2v}, \emph{V2XSim} \cite{li2022v2x}, and the real-world \emph{V2V4Real} \cite{xu2023v2v4real}. For LiDAR-based 3D object detection, we report Average Precision (AP) at Intersection over Union (IoU) thresholds of 0.3, 0.5, and 0.7.

\noindent
\textbf{Implementation Details.}
We implement BSAT using OpenCOOD \cite{xu2022opv2v}. The key hyperparameters are set as $\sigma_e=0.3$, $p_a=0.1$, $p_p=0.5$, $\alpha_1=1$, $\alpha_2=2$, $\alpha_3=0.2$, and $\alpha_4=10$. We set $(\sigma_{ll},\sigma_{lh})$ to $(0.35,0.4)$ for OPV2V and V2V4Real, and $(0.4,0.45)$ for V2XSim. We use $\gamma=5$ in PRL to improve initial recall and $\gamma=2$ in subsequent stages. Models are optimized with AdamW \cite{loshchilov2017decoupled}, using a learning rate of $0.0005$ for PRL to stabilize training with sparse initial labels and $0.002$ thereafter. Other settings follow previous works \cite{lu2023robust, han2025codts}. All models are trained on NVIDIA RTX 3090 GPUs.

\noindent
\textbf{Benchmarks.}\label{sec:setting}
We consider three supervision settings: (1) \emph{fully supervised (F)}, following standard collaborative perception settings; (2) \emph{sparse supervised (S)}, following \cite{han2025codts}, with one annotated box per agent per frame; and (3) \emph{self-supervised (N, no manual labels)}, following \cite{xia2025learning}, where shared object locations and dimensions from collaborative agents provide initial bounding-box labels. Although BSAT targets self-supervised learning, these shared-information labels can be replaced by sparse annotations, enabling evaluation under the S setting. We adopt FCooper \cite{chen2019f}, AttFuse \cite{xu2022opv2v}, and V2XViT \cite{xu2022v2x} as representative intermediate-fusion baselines. Under sparse supervision, we compare with SSC3OD \cite{han2023ssc3od}, HINTED \cite{xia2024hinted}, and CoDTS \cite{han2025codts}; under self-supervision, we compare with DOtA \cite{xia2025learning}. Following prior work, all methods use PointPillars \cite{lang2019pointpillars} with a grid size of $0.4\,\mathrm{m}\times0.4\,\mathrm{m}$. The number of agents varies dynamically in OPV2V and V2XSim, with a maximum of 5, while V2V4Real always contains 2 agents.

\subsection{Quantitative Evaluation}

\textbf{Comparison with Self-supervised Methods.} \emph{DOtA} \cite{xia2025learning} is the prior self-supervised 3D object detection method specifically designed for collaborative perception. It has demonstrated superior performance over previous unsupervised methods developed for single-agent scenarios \cite{ester1996density, you2022learning, zhang2023simple, wu2024commonsense}. As shown in Table~\ref{tab:main_res}, BSAT significantly outperforms DOtA across all three datasets and fusion schemes. For instance, on OPV2V with AttFuse, BSAT achieves 63.43\% AP@0.7, more than doubling DOtA's 29.61\%. This superiority is primarily attributed to our comprehensive exploitation of multi-agent collaboration. Specifically, we leverage \emph{late collaboration} to efficiently improve pseudo-label recall, \emph{early collaboration} to optimize pseudo-label quality, and multi-agent information redundancy to learn robust representations. In contrast, DOtA incorporates multi-agent perspectives only during pseudo-label filtering, resulting in lower-quality pseudo-labels and ultimately limiting its final AP performance. Table~\ref{tab:p_label} further confirms this advantage: at IoU 0.3 on OPV2V, BSAT achieves 90.9\% recall and 90.1\% precision, whereas DOtA reaches only 64.2\% recall.

\noindent
\textbf{Comparison with Sparse-supervised Methods.}
As shown in Table~\ref{tab:main_res}, BSAT approaches or exceeds the sparse-supervised SOTA, \emph{CoDTS} \cite{han2025codts}, on OPV2V and V2XSim. CoDTS relies on a single collaboration paradigm and directly trains a complex intermediate-collaboration teacher from sparse initial labels, which may constrain the quality of pseudo-labels used in subsequent optimization. In contrast, we first train a simpler single-agent detector and progressively exploit complementary collaboration paradigms to improve pseudo-label recall and quality, thereby providing stronger supervision for subsequent training. On V2V4Real, which contains only 2 agents, the benefits of multi-agent information sharing are naturally smaller than on datasets with up to 5 agents. Nevertheless, BSAT remains competitive on V2V4Real, while its stronger gains on the other datasets further demonstrate its ability to exploit richer multi-agent collaboration effectively.

\noindent
\textbf{Further Analysis and Comparisons.}
Table~\ref{tab:p_label} shows that, on OPV2V, the PRE module substantially improves pseudo-label recall and precision over PRL, demonstrating its effectiveness in enhancing pseudo-label quality. Detector-level results reported in the Supplementary Material further show that PRE yields larger improvements at stricter IoU thresholds, indicating that it notably improves pseudo-label localization and regression accuracy, consistent with its design objective. Table~\ref{tab:main_res} further shows that, on OPV2V and V2XSim, the AP@0.3 and AP@0.5 of our self-supervised method under different fusion schemes approach or even exceed those of the sparse-supervised CoDTS, substantially narrowing the gap between self-supervised methods and fully supervised baselines. Under sparse supervision, this gap is further reduced. These findings demonstrate the effectiveness of BSAT for label-efficient collaborative perception and suggest that more effective exploitation of multi-agent collaboration can substantially reduce the dependence on dense manual annotations while maintaining strong detection performance across diverse datasets and intermediate-fusion architectures.

\begin{figure}[t]
\centering
\includegraphics[width=0.96\columnwidth]{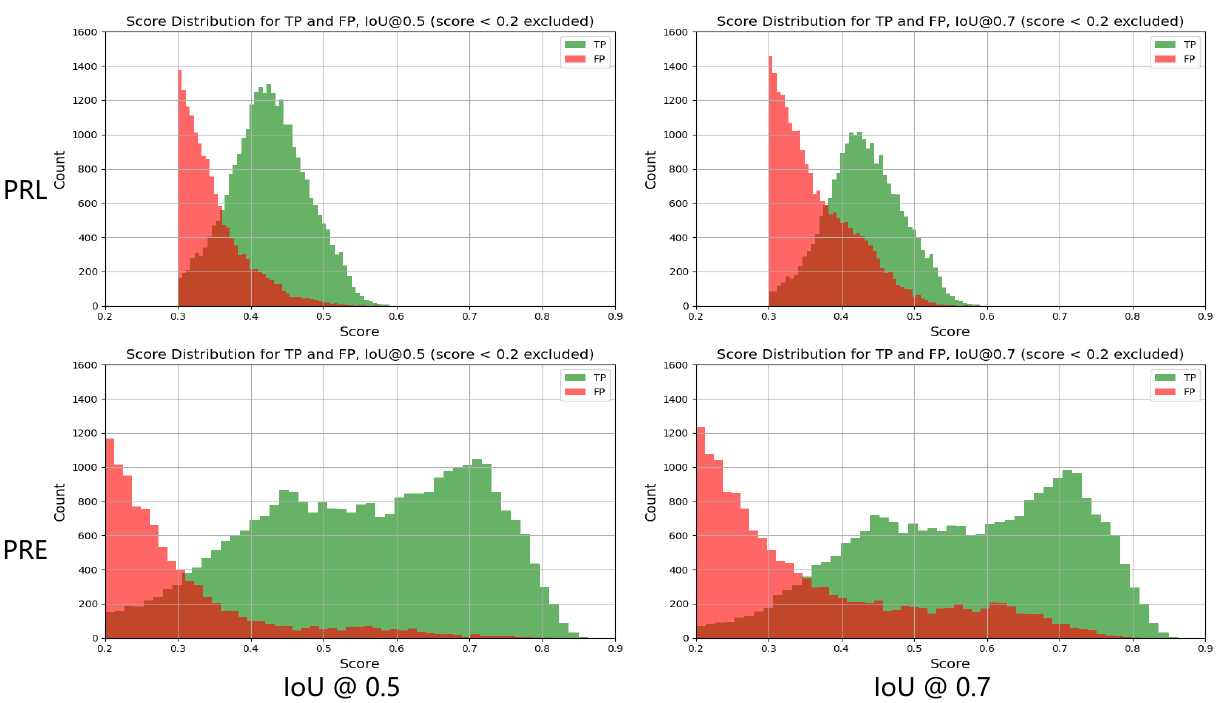}
\caption{Confidence-score distributions of True Positive (TP) and False Positive (FP) predictions at IoU 0.5 and 0.7 on OPV2V. The x-axis of each column is aligned.}
\label{fig:vis_label_score}
\end{figure}

\subsection{Qualitative and Pseudo-Label Analysis}

\noindent
\textbf{Pseudo-label Quality.}
Fig.~\ref{fig:vis_label_score} compares the confidence-score distributions of TPs and FPs in PRL and PRE. In PRL, predictions above 0.35 contain a relatively high proportion of TPs, enabling reasonable initial pseudo-labels. However, sparse supervision and single-agent inputs lead to generally low confidence scores and limited TP--FP separability, especially at high IoU thresholds. After PRE, the separation improves substantially: at low IoU thresholds, FPs above 0.3 are greatly reduced and become nearly absent at higher confidence.

\begin{figure}[t]
\centering
\includegraphics[width=\columnwidth]{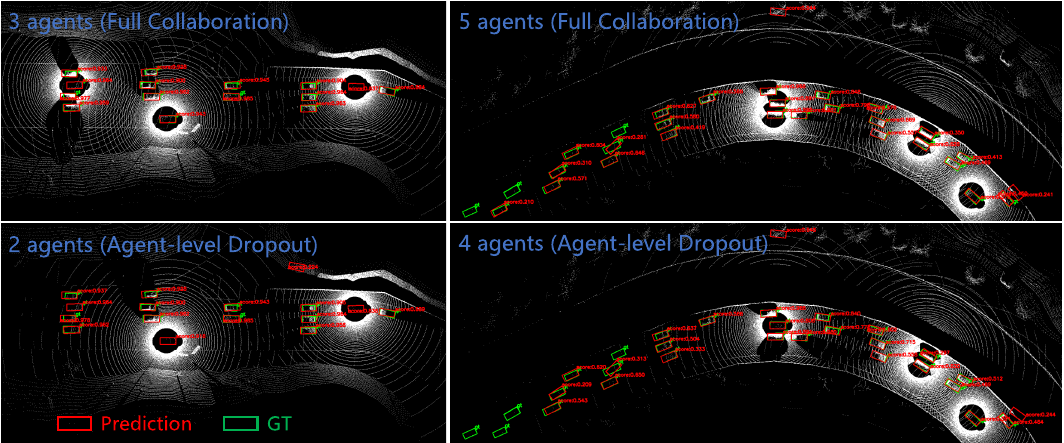}
\caption{Agent-level Dropout in redundant conditions.}
\label{fig:agent_drop}
\end{figure}

\noindent
\textbf{Agent-level Dropout.}
Fig.~\ref{fig:agent_drop} compares detection results under full collaboration and Agent-level Dropout. When the number of agents is reduced from 3 to 2 or from 5 to 4, most objects remain accurately detected, demonstrating substantial redundancy in overlapping multi-agent observations. By randomly dropping collaborators during training, Agent-level Dropout prevents reliance on specific agents and encourages more robust representations.

\begin{table}[t]
\centering
{\small
\setlength{\tabcolsep}{2.8pt}

\begin{tabular}[c]{@{}ccc|cc@{}}
\toprule
PRL & PRE & TSM & @0.5 & @0.7 \\
\midrule
& & & 19.81 & 17.05 \\
\checkmark & & & 68.06 & 50.84 \\
& \checkmark & & 20.42 & 18.45 \\
& & \checkmark & 21.24 & 18.37 \\
\checkmark & \checkmark &
& 79.61 & 63.12 \\
& \checkmark & \checkmark
& 21.77 & 18.36 \\
\checkmark & & \checkmark
& 68.93 & 51.42 \\
\checkmark & \checkmark & \checkmark
& \textbf{80.36} & \textbf{63.74} \\
\bottomrule
\end{tabular}
\hfill
\begin{tabular}[c]{@{}ccc|cc@{}}
\toprule
$\sigma_{ll}$ & $\sigma_{lh}$ & $\sigma_e$
& @0.5 & @0.7 \\
\midrule
0.40 & 0.45 & 0.30 & \textbf{80.36} & \textbf{63.74} \\
\midrule
0.35 & 0.45 & 0.30 & 79.15 & 62.76 \\
0.45 & 0.45 & 0.30 & 78.04 & 61.52 \\
\midrule
0.40 & 0.40 & 0.30 & 80.10 & 63.15 \\
0.40 & 0.50 & 0.30 & 80.04 & 63.43 \\
\midrule
0.40 & 0.45 & 0.25 & 80.19 & 61.89 \\
0.40 & 0.45 & 0.35 & 78.49 & 62.23 \\
\bottomrule
\end{tabular}
}
\caption{Ablation studies on V2XSim with AttFuse. \textbf{Left}: effects of PRL, PRE, and TSM. \textbf{Right}: sensitivity to confidence thresholds. Results are reported as AP at IoU thresholds of 0.5 and 0.7. ``TSM'' denotes teacher--student modeling.}
\label{tab:ablation}
\end{table}

\subsection{Ablation Studies}

\noindent
\textbf{Key Components.}
Table~\ref{tab:ablation} (left) shows that PRL provides the largest initial gain by substantially improving pseudo-label recall. Adding PRE further improves AP@0.5 and AP@0.7 by 11.55 and 12.28 points, respectively, as dense multi-agent observations enhance pseudo-label localization and regression. TSM provides additional gains by mitigating noisy supervision. In contrast, PRE alone is ineffective because the low-recall initial labels provide insufficient supervision for the early-collaboration detector.

\noindent
\textbf{Confidence Thresholds.}
Table~\ref{tab:ablation} (right) shows the expected precision--recall trade-off: low thresholds introduce more false positives, whereas high thresholds discard useful candidates. Performance is more sensitive to $\sigma_{ll}$ and $\sigma_e$ than to $\sigma_{lh}$, while remaining stable around the selected configuration.

\begin{figure}[t]
\centering
\includegraphics[width=\columnwidth]{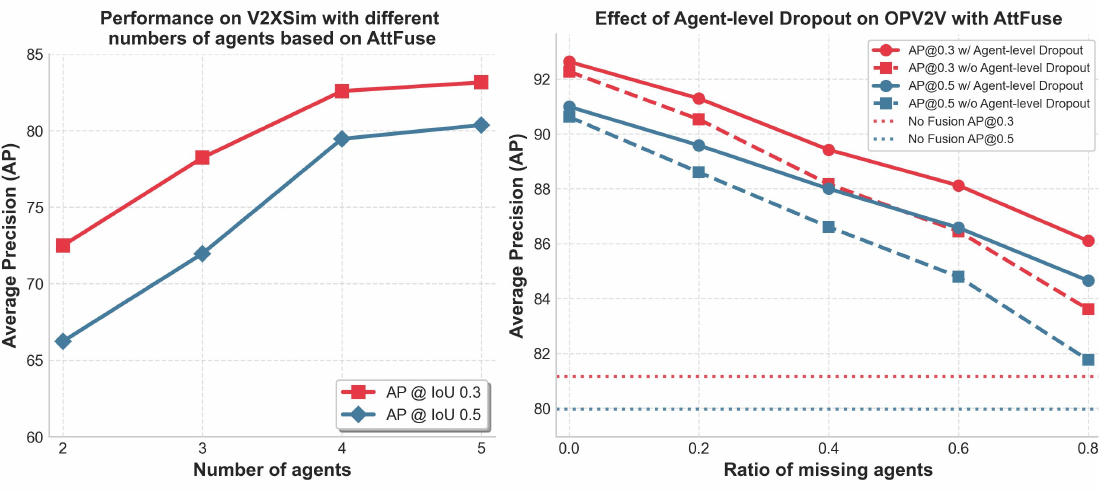}
\caption{Effects of agent availability and Agent-level Dropout with AttFuse.}
\label{fig:agent_ablation}
\end{figure}

\noindent
\textbf{Agent-level Dropout.}
Fig.~\ref{fig:agent_ablation} evaluates Agent-level Dropout from two perspectives. Performance first improves and then nearly saturates as more agents participate, indicating considerable redundancy in multi-agent observations. When collaborators are progressively removed, training with Agent-level Dropout consistently outperforms training without it, with a larger advantage under higher missing-agent ratios. Even under severe agent loss, performance remains above the no-fusion baselines, demonstrating reduced reliance on specific agents and improved robustness to dynamic collaboration.

\section{Conclusion}
\label{sec:con}

In this paper, we propose BSAT, a self-supervised collaborative 3D object detection framework comprising Progressive Pseudo-Label Generation and Robust Model Training. It exploits complementary multi-agent collaboration paradigms to generate high-quality pseudo-labels and train a practical, robust intermediate collaboration model without manual annotations. Experiments on multiple datasets show that BSAT consistently outperforms prior self-supervised methods and approaches fully supervised baselines on several metrics. These results highlight the potential of multi-agent collaboration to reduce annotation dependence.

\section*{Acknowledgments}
This work is supported by the National Key Research and Development Plan (2024YFB3309302), the National Natural Science Foundation of China (62506111 and 6260073794), the Beijing Natural Science Foundation (L0259044), the China Postdoctoral Science Foundation (2025M781468), the Postdoctoral Fellowship Program of CPSF (GZC20251098), the Research Program of State Key Laboratory of Complex and Critical Software Environment, and the Fundamental Research Funds for the Central Universities.

{\small
\setlength{\bibsep}{1pt plus 0.5pt minus 0.5pt}
\bibliography{main}}
\twocolumn[{\centering\LARGE\bfseries Supplementary Material\par\bigskip}]
\appendix
\raggedbottom
\setcounter{secnumdepth}{1}
\setcounter{table}{0}
\setcounter{figure}{0}
\setcounter{equation}{0}
\renewcommand{\thetable}{\Alph{table}}
\renewcommand{\thefigure}{\Alph{figure}}
\renewcommand{\theequation}{S\arabic{equation}}

\section{Discussion on Self-Supervised and Sparse-Supervised Settings}
Similar to DOtA \cite{xia2025learning}, our self-supervised approach constructs initial sparse labels by leveraging shared information between collaborative agents, which closely resembles the sparse-supervised setting. On OPV2V (Table~\ref{tab:main_res}), self-supervised BSAT trails sparse-supervised CoDTS \cite{han2025codts} at AP@0.7. With sparse supervision and no hyperparameter retuning, BSAT surpasses CoDTS at AP@0.7 on all three OPV2V backbones. Experimental results in Table~\ref{tab:self_sparse_exp} indicate that this is not an isolated phenomenon; directly migrating CoDTS to the self-supervised setting also results in a substantial performance drop. We provide a detailed discussion of this phenomenon below.

\begin{table}[!htbp]
\centering
{
\setlength{\tabcolsep}{4.5pt}
\begin{tabular}{lccc}
\toprule
Setting & AP@0.3 & AP@0.5 & AP@0.7 \\
\midrule
Sparse-supervised & 90.10 & 82.27 & 59.24 \\
Self-supervised & 54.11 & 47.11 & 20.61 \\
Sparse-supervised (Eq.) & 89.74 & 82.06 & 59.45 \\
\bottomrule
\end{tabular}}
\caption{Performance of CoDTS \cite{han2025codts} with FCooper \cite{chen2019f} under different settings on the OPV2V \cite{xu2022opv2v} dataset.}
\label{tab:self_sparse_exp}
\end{table}

\textbf{Differences in Initial Labels Between Supervision Settings.}
We argue that the disparity in initial labels between the two settings manifests in two primary aspects:
\begin{itemize}
    \item \textbf{Average number of annotations per frame.} In the sparse-supervised setting, one target is annotated per agent perspective. When $n$ agents collaborate, the number of annotations is approximately $n$ (though it may be slightly less due to multiple agents annotating the same target). In the self-supervised setting, when $n$ agents collaborate, $n-1$ agents (excluding the ego agent) serve as targets, resulting in $n-1$ annotations. Thus, on average, self-supervised settings provide fewer initial labels than sparse-supervised ones, which may contribute to lower performance.
    \item \textbf{Data distribution of bounding boxes.} Annotations in the sparse-supervised setting are randomly selected from diverse targets, exhibiting significant variations in size. Conversely, labels in the self-supervised setting are derived exclusively from the collaborating agents themselves, resulting in nearly zero size diversity. Consequently, models under self-supervised conditions struggle to learn target size variations and tend to overfit to the dimensions of the collaborative agents. This lack of diversity primarily impacts the model's regression of object dimensions rather than classification or localization, leading to a more pronounced decline in AP@0.7.
\end{itemize}

\begin{table*}[t]
\centering
{
\setlength{\tabcolsep}{4pt}
\begin{tabular}{l|c|ccc|ccc}
\toprule
Type & Boxes/frame & $\mu_h$ & $\mu_w$ & $\mu_l$ & $\sigma_h$ & $\sigma_w$ & $\sigma_l$ \\
\midrule
Fully-supervised & 15.18 & 1.5485 & 2.0026 & 4.5471 & 0.1455 & 0.1346 & 0.5196 \\
Sparse-supervised & 2.13 & 1.5523 & 2.0106 & 4.5597 & 0.1358 & 0.1213 & 0.5054 \\
Self-supervised & 1.53 & 1.5105 & 2.1283 & 4.9010 & 0.0019 & 0.0018 & 0.0045 \\
Sparse-supervised (Eq.) & 1.51 & 1.5537 & 2.0095 & 4.5562 & 0.1364 & 0.1213 & 0.5073 \\
\bottomrule
\end{tabular}}
\caption{Statistical results of annotations under different settings on the OPV2V \cite{xu2022opv2v} dataset.}
\label{tab:self_sparse_st}
\end{table*}

\begin{table*}[t]
\centering
{
\setlength{\tabcolsep}{2.2pt}
\begin{tabular}{c|c|ccc|ccc|ccc}
\toprule
Setting & Method & $\mu_h$ & $\mu_w$ & $\mu_l$ & $\sigma_h$ & $\sigma_w$ & $\sigma_l$ & AP@0.3 & AP@0.5 & AP@0.7 \\
\midrule
\multirow{3}{*}{Self-supervised}
& Ours (PRL) & 1.5035 & 2.1127 & 4.8704 & 0.0200 & 0.0319 & 0.0710 & 82.31 & 80.88 & 54.31 \\
& Ours (PRE) & 1.4971 & 2.0981 & 4.8372 & 0.0273 & 0.0392 & 0.0896 & 90.16 & 89.82 & 69.11 \\
& Ours & 1.4988 & 2.1004 & 4.8430 & 0.0148 & 0.0220 & 0.0478 & 92.63 & 90.99 & 63.43 \\
\midrule
\multirow{3}{*}{Sparse-supervised}
& Ours (PRL) & 1.5381 & 1.9665 & 4.4067 & 0.1199 & 0.0784 & 0.3946 & 86.78 & 85.99 & 79.17 \\
& Ours (PRE) & 1.5440 & 1.9629 & 4.3897 & 0.1124 & 0.0691 & 0.3247 & 92.18 & 91.83 & 87.57 \\
& Ours & 1.5488 & 1.9682 & 4.3933 & 0.1008 & 0.0562 & 0.2729 & 92.54 & 91.03 & 81.36 \\
\bottomrule
\end{tabular}}
\caption{Statistical results of predictions under different settings on the OPV2V \cite{xu2022opv2v} dataset with AttFuse \cite{xu2022opv2v}.}
\label{tab:self_sparse_size}
\end{table*}

To isolate the impact of the ``average number of annotations per frame,'' we introduced an additional setting: \textbf{Sparse-supervised (Equivalent)}. This setting randomly removes a portion of initial sparse labels so that the average annotation count approximates that of the self-supervised setting. Table~\ref{tab:self_sparse_st} provides statistical information for these settings. In the sparse-supervised scenario, there are 2.13 labels per frame with high variance and a mean size close to the dataset average. In the self-supervised scenario, the average is only 1.53 labels per frame with nearly zero variance and a biased mean size. The Sparse-supervised (Equivalent) setting averages 1.51 labels per frame, close to the self-supervised average of 1.53, while preserving the size variation and mean dimensions of the sparse annotations.

\textbf{CoDTS Performance Across Settings.}
As shown in Table~\ref{tab:self_sparse_exp}, migrating CoDTS to the self-supervised setting causes AP@0.3/AP@0.5/AP@0.7 to drop sharply from 90.10/82.27/59.24 to 54.11/47.11/20.61. In contrast, under the Sparse-supervised (Equivalent) condition, the scores remain at 89.74/82.06/59.45, showing minimal difference from the standard sparse-supervised results. This demonstrates that the difference in annotation quantity is not the primary cause of the performance collapse.

\textbf{Analysis of BSAT Prediction Box Sizes.}
Table~\ref{tab:self_sparse_size} presents the AP and predicted box size statistics for BSAT. In self-supervised settings, the standard deviation of BSAT's output box sizes is small, and the mean size significantly deviates from the ground truth. Under sparse-supervised conditions, both the mean and standard deviation align closely with the ground truth. These findings confirm that the difference in the initial label data distribution is the root cause of the performance disparity between self-supervised and sparse-supervised settings. Furthermore, our analysis indicates that the PRE module can autonomously learn the target size distribution from denser LiDAR point clouds, partially mitigating the performance issues caused by the concentrated size distribution of initial labels. This further validates the necessity of the PRE module.

\section{Further Discussion on Component Ablation}

\begin{figure}[t]
\centering
\includegraphics[width=\columnwidth]{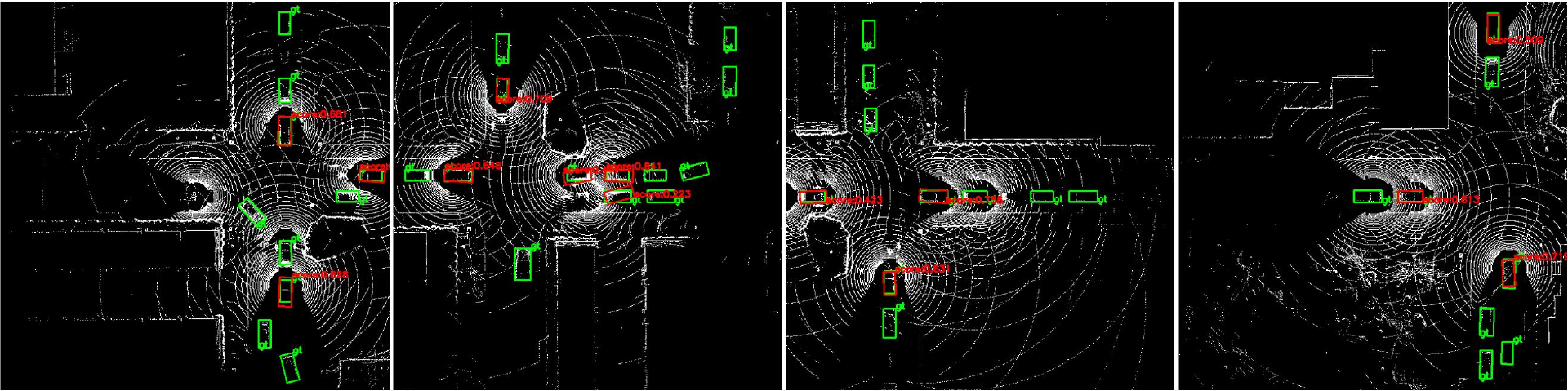}
\caption{Visualization of the results obtained by directly training the PRE module using the initial labels. Red indicates predicted boxes or pseudo-labels, and green denotes Ground Truth (GT) boxes.}
\label{fig:vis_pre}
\end{figure}

In the component ablation of the main paper, we observe that skipping PRL and directly training PRE using initial labels yields poor results, performing only slightly better than direct training with initial labels. The visualization in Figure~\ref{fig:vis_pre} explains the underlying cause: in the PRE stage, the input consists of the merged global point cloud. Due to the scanning characteristics of LiDAR sensors, each collaborative agent is situated at the center of its own ``concentric circle'' scanning pattern. Crucially, the initial labels in the self-supervised setting (derived from shared information) are positioned precisely at these agent locations.

This \textbf{extreme spatial coupling} causes the model to suffer from severe overfitting during the initial training phase. An early-collaboration model with a global perspective tends to learn a spurious correlation---that ``targets exist only at the centers of concentric scanning patterns''---while failing to extract features from other non-agent vehicles in the environment. Due to the lack of spatial distribution diversity and size variation in the initial labels, the complex early-collaboration module cannot generalize beyond the scanning centers without sufficient supervisory signals.

This phenomenon strongly supports our arguments regarding model selection in the initial stage:
\begin{itemize}
    \item \textbf{Limits of a global view.} Early-collaboration models (such as PRE) operate from a global perspective. When supervised by labels with such a singular spatial pattern (i.e., only at scan centers), the model amplifies the positional bias of the initial labels rather than capturing global distribution laws, leading to training failure.
    \item \textbf{Robustness through structural simplicity.} In contrast, the single-agent detector (PRL stage) receives only local-perspective inputs. Due to its limited field of view, it cannot ``perceive'' the global spatial regularity centered around multiple agents. This structural simplicity becomes an advantage: it forces the model to learn more generalized geometric features within the local point cloud instead of exploiting global positional shortcuts. Consequently, the single-agent detector is more tractable to train in the initial stage, allowing it to break the ``scan-center'' bias by mining potential instances and providing spatially well-distributed pseudo-labels for the subsequent PRE stage.
\end{itemize}

\begin{table}[t]
\centering
{\small
\setlength{\tabcolsep}{3.2pt}
\begin{tabular}{lcc}
\toprule
Stages & FCooper & AttFuse \\
& AP@0.3/0.5/0.7 & AP@0.3/0.5/0.7 \\
\midrule
Direct & 21.38/18.24/13.12 & 20.31/19.81/17.05 \\
PRL & 64.07/54.70/38.21 & 70.74/68.06/50.84 \\
PRE & 21.32/19.47/15.64 & 20.84/20.42/18.45 \\
TSM & 22.10/19.83/13.91 & 22.84/21.24/18.37 \\
PRL+PRE & 76.52/68.97/50.24 & 82.59/79.61/63.12 \\
PRE+TSM & 21.79/19.25/15.56 & 22.34/21.77/18.36 \\
PRL+TSM & 64.89/55.92/39.58 & 71.36/68.93/51.42 \\
Full & \textbf{76.90/69.61/51.76} & \textbf{83.15/80.36/63.74} \\
\bottomrule
\end{tabular}}
\caption{Complete component ablation on V2XSim. TSM denotes teacher--student modeling.}
\label{tab:component_full}
\end{table}

\textbf{Effectiveness of Key Components.}
Table~\ref{tab:component_full} illustrates the impact of each key component. Since the PRL module provides pseudo-labels with high recall, it significantly improves AP compared to the baseline trained only with sparse shared information. The introduction of PRE further boosts performance; specifically, as PRE refines the regression precision of pseudo-labels, AP@0.7 increases by 12.03 and 12.28 for FCooper \cite{chen2019f} and AttFuse \cite{xu2022opv2v}, respectively. The TSM module effectively mitigates noise amplification and encourages the model to learn robust representations, further enhancing performance. Additionally, we observe that removing PRL and utilizing only PRE results in marginal gains compared to direct training. This is because supervising the early-collaboration model with extremely low-recall shared information is insufficient for the model to learn effective features, consistent with the analysis above.

\section{Further Ablations}

\subsection{Fine-Grained Component Ablation}

Table~\ref{tab:fine_ablation} extends the component ablation in Table~\ref{tab:ablation} and separates the collaboration stages from GT-Sampling (GTS), focal-loss tuning, backbone initialization (BI), and teacher--student distillation (TSD). The ``No LF/PRE'' variant shows a much larger drop in AP@0.7 than either variant without BI or TSD. Using only late collaboration and PRE without the remaining PRL design reaches 60.53/57.20/42.18, while lowering the PRL threshold from 0.35 to 0.05 raises recall but remains 8.20 AP below the full model at IoU 0.7. Increasing focal-loss $\gamma$ is a useful but insufficient single-agent improvement. In contrast, once PRL and PRE are in place, removing BI increases AP@0.7 by 0.04 points and removing TSD decreases it by 0.25 points. Thus, standard engineering choices improve optimization, but the dominant gain comes from combining local learning, late-collaboration recall expansion, and early-collaboration refinement.

\begin{table}[t]
\centering
{
\setlength{\tabcolsep}{3.2pt}
\begin{tabular}{lccc}
\toprule
Variant & AP@0.3 & AP@0.5 & AP@0.7 \\
\midrule
Full BSAT & 92.63 & 90.99 & 63.43 \\
No LF/PRE & 74.18 & 71.82 & 49.46 \\
LF+PRE only & 60.53 & 57.20 & 42.18 \\
Low-threshold+LF+PRE & 88.59 & 85.64 & 55.23 \\
$\gamma$+LF+PRE & 90.62 & 89.20 & 62.52 \\
$\gamma$+LF+PRE+BI+TSD & 91.08 & 89.69 & 62.56 \\
GTS+LF+PRE+BI+TSD & 79.28 & 75.53 & 51.90 \\
Full w/o BI & 92.55 & 90.67 & 63.47 \\
Full w/o TSD & 91.74 & 90.02 & 63.18 \\
\bottomrule
\end{tabular}}
\caption{Fine-grained ablation on OPV2V. GTS: GT-Sampling; LF: late fusion; BI: backbone initialization; TSD: teacher--student distillation. ``Low-threshold'' changes $\sigma_{ll}$ from 0.35 to 0.05.}
\label{tab:fine_ablation}
\end{table}

\subsection{Sensitivity and Robustness}

\begin{figure}[!t]
\centering
\includegraphics[width=\columnwidth]{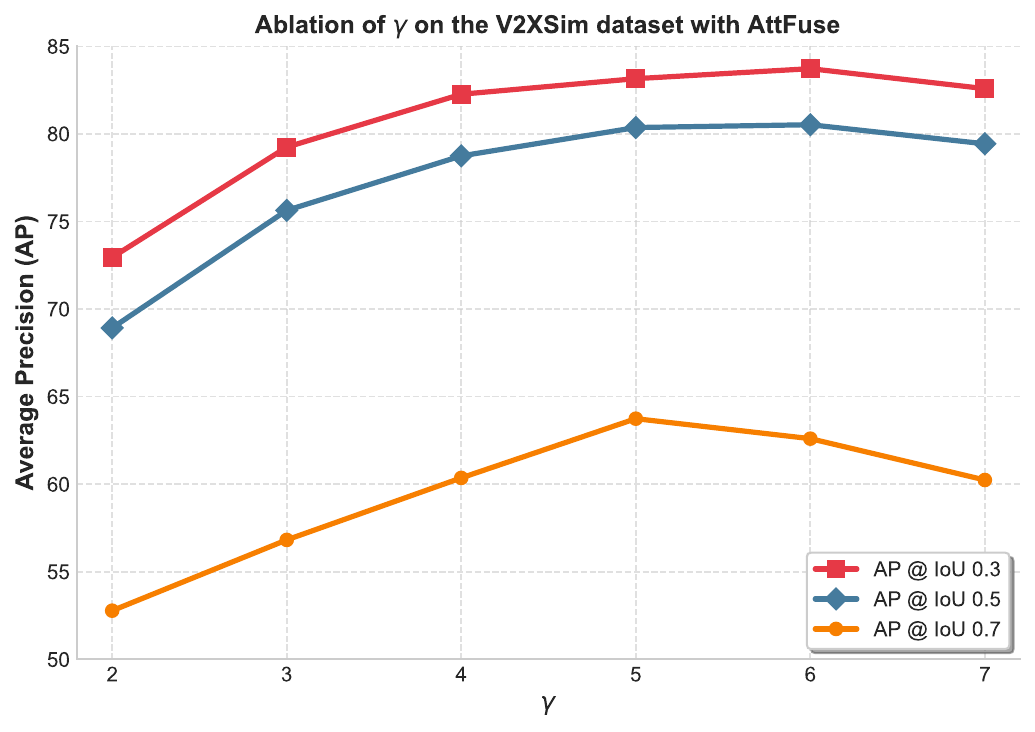}
\caption{Ablation of $\gamma$ in PRL on V2XSim with AttFuse.}
\label{fig:gamma}
\end{figure}

\begin{table}[t]
\centering
{
\setlength{\tabcolsep}{5pt}
\begin{tabular}{ccccc}
\toprule
Dropout & Rate & AP@0.3 & AP@0.5 & AP@0.7 \\
\midrule
\multirow{4}{*}{Agent} & 0.0 & 82.87 & 79.84 & 63.42 \\
& 0.1 & \textbf{83.15} & 80.36 & \textbf{63.74} \\
& 0.2 & 83.09 & \textbf{80.38} & 63.51 \\
& 0.3 & 82.37 & 79.72 & 62.27 \\
\midrule
\multirow{4}{*}{Point} & 0.0 & 82.62 & 79.52 & 63.51 \\
& 0.25 & 82.83 & 79.95 & 63.60 \\
& 0.5 & \textbf{83.15} & \textbf{80.36} & \textbf{63.74} \\
& 0.75 & 80.76 & 78.73 & 62.24 \\
\bottomrule
\end{tabular}}
\caption{Agent- and Point-level Dropout on V2XSim with AttFuse. Moderate corruption improves robustness; excessive corruption removes useful geometry.}
\label{tab:dropout}
\end{table}

\begin{table}[t]
\centering
{
\setlength{\tabcolsep}{2.7pt}
\begin{tabular}{ccc|ccc}
\toprule
$\sigma_{ll}$ & $\sigma_{lh}$ & $\sigma_e$ & AP@0.3 & AP@0.5 & AP@0.7 \\
\midrule
0.40 & 0.45 & 0.30 & 83.15 & \textbf{80.36} & \textbf{63.74} \\
0.35 & 0.45 & 0.30 & 81.64 & 79.15 & 62.76 \\
0.45 & 0.45 & 0.30 & 79.49 & 78.04 & 61.52 \\
0.40 & 0.40 & 0.30 & 83.42 & 80.10 & 63.15 \\
0.40 & 0.50 & 0.30 & 82.96 & 80.04 & 63.43 \\
0.40 & 0.45 & 0.25 & \textbf{83.76} & 80.19 & 61.89 \\
0.40 & 0.45 & 0.35 & 81.52 & 78.49 & 62.23 \\
\bottomrule
\end{tabular}}
\caption{Confidence-threshold sensitivity on V2XSim with AttFuse.}
\label{tab:sensitivity}
\end{table}

\textbf{Impact of $\gamma$ in Focal Loss.}
We investigate the influence of the modulating factor $\gamma$ in Focal Loss on perception performance. As shown in Figure~\ref{fig:gamma}, increasing $\gamma$ from the standard value of 2 to 5 significantly enhances detection accuracy across all IoU thresholds. A lower $\gamma$ leads to insufficient mining of unannotated foreground targets, which limits performance due to low recall. Conversely, when $\gamma$ is excessively high (e.g., $\gamma\geq6$), AP@0.7 begins to decline. This is primarily because the model focuses too heavily on hard samples or noise, leading to reduced precision.

\textbf{Impact of Agent-level Dropout ($p_a$).}
As shown in Table~\ref{tab:dropout}, introducing Agent-level Dropout effectively improves model robustness. When $p_a=0.1$ or $0.2$, the model outperforms the baseline ($p_a=0.0$) across all metrics. This proves that randomly dropping agents forces the model to learn more generalized collaborative representations. However, an excessive dropout rate (e.g., $p_a=0.3$) causes a performance decline due to the loss of critical collaborative information during training.

\begin{figure*}[!t]
\centering
\includegraphics[width=\textwidth]{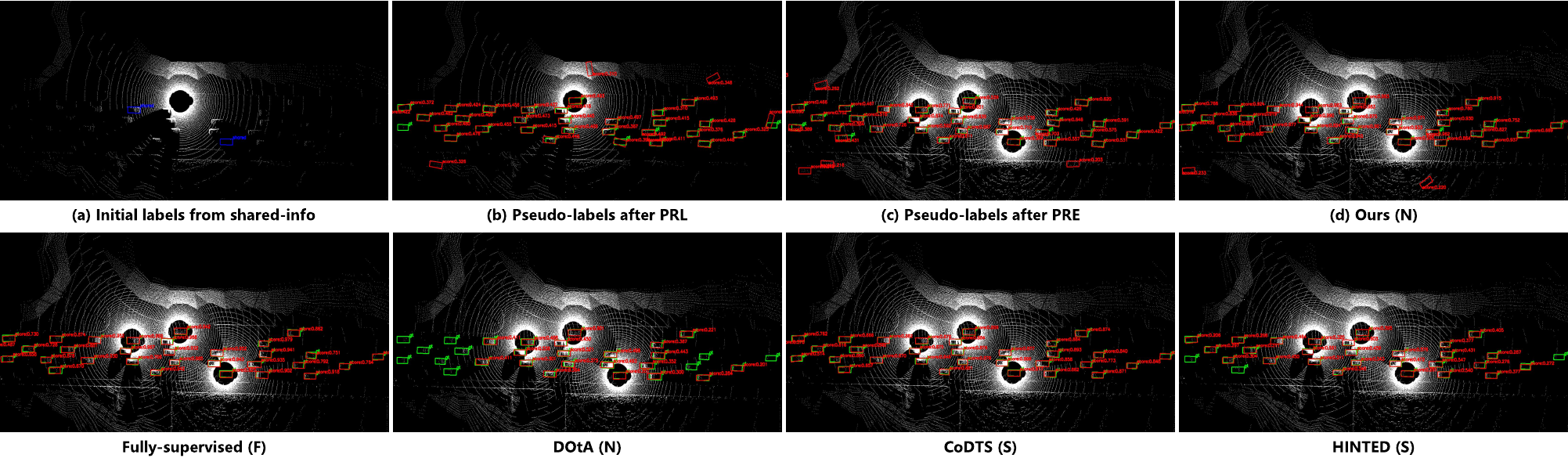}
\caption{Visualization of detection results on the OPV2V \cite{xu2022opv2v} dataset based on AttFuse \cite{xu2022opv2v}. Blue indicates initial labels derived from shared information, red indicates predicted boxes or pseudo-labels, and green denotes Ground Truth (GT) boxes.}
\label{fig:vis_main}
\end{figure*}

\textbf{Impact of Point-level Dropout ($p_p$).}
Randomly dropping points at the LiDAR level also serves as a regularization effect. Results in Table~\ref{tab:dropout} indicate that optimal performance is achieved at $p_p=0.5$, with AP@0.3/AP@0.5/AP@0.7 reaching 83.15/80.36/63.74, compared to 82.62/79.52/63.51 without dropout. This suggests that moderate point-cloud sparsity enhances model robustness. Nevertheless, an overly high dropout rate (e.g., $p_p=0.75$) leads to excessively sparse point clouds, resulting in the loss of crucial geometric structural features and a significant degradation in detection accuracy.

\begin{table*}[!t]
\centering
{
\setlength{\tabcolsep}{2.8pt}
\begin{tabular}{c|ccc|ccc|ccc}
\toprule
\multirow{2}{*}{Noise $\sigma$} & \multicolumn{3}{c|}{PRL} & \multicolumn{3}{c|}{PRE} & \multicolumn{3}{c}{Final} \\
& AP@0.3 & AP@0.5 & AP@0.7 & AP@0.3 & AP@0.5 & AP@0.7 & AP@0.3 & AP@0.5 & AP@0.7 \\
\midrule
0.0 m & 82.31 & 80.88 & 54.31 & 90.16 & 89.82 & 69.11 & 92.63 & 90.99 & 63.43 \\
0.1 m & 81.67 & 79.89 & 53.39 & 89.86 & 89.30 & 68.46 & 92.15 & 90.27 & 62.66 \\
0.2 m & 81.06 & 79.16 & 51.82 & 89.36 & 88.63 & 67.50 & 91.61 & 89.73 & 61.47 \\
0.3 m & 80.17 & 78.62 & 50.14 & 88.52 & 87.91 & 66.08 & 90.96 & 89.04 & 59.96 \\
\bottomrule
\end{tabular}}
\caption{AP under zero-mean Gaussian pose noise on OPV2V with AttFuse. The standard deviation is applied to relative localization.}
\label{tab:pose_noise}
\end{table*}

\textbf{Impact of Confidence Thresholds.}
Table~\ref{tab:sensitivity} analyzes the confidence thresholds. BSAT is robust to $\sigma_{lh}$ and slightly sensitive to $\sigma_{ll}$ and $\sigma_e$, which directly affect pseudo-label recall and filtering quality. However, the variation is controlled: AP@0.7 ranges from 61.52 to 63.74, and even the worst setting remains well above DOtA's 39.69 on the same dataset and backbone. This shows that BSAT does not rely on a fragile hyperparameter choice.

\section{Additional Experiments}

\subsection{Qualitative Visualization}

Figure~\ref{fig:vis_main} visualizes detection results and intermediate pseudo-labels for BSAT and baselines. The figure compares BSAT with DOtA \cite{xia2025learning}, HINTED \cite{xia2024hinted}, CoDTS \cite{han2025codts}, and a fully supervised baseline. On OPV2V with AttFuse, self-supervised BSAT outperforms DOtA and the sparse-supervised SSC3OD \cite{han2023ssc3od} at all three IoU thresholds (Table~\ref{tab:full_results}). In terms of recall, BSAT approaches the performance of sparse-supervised CoDTS and the fully supervised baseline. Despite localization and regression gaps compared to supervised models, our scheme remains entirely independent of manual labels; the causes for these gaps are analyzed in detail in the preceding self-versus-sparse discussion.

\subsection{Localization Noise}

Table~\ref{tab:pose_noise} reports the effect of localization noise at all three IoU thresholds. Performance degrades gradually as the localization standard deviation increases. At $\sigma=0.3$ m, PRL, PRE, and the final model lose 4.17, 3.03, and 3.47 AP@0.7, respectively, while their AP@0.3 losses remain only 2.14, 1.64, and 1.67. PRE is the least sensitive because early collaboration exposes the detector to denser overlapping geometry and can partially compensate for small alignment errors. The remaining high-IoU degradation is expected because even modest pose perturbations directly affect precise box alignment.

\subsection{Offline Training Cost and Online Deployment}

PRL, PRE, and TSM are offline, and only the final intermediate-collaboration teacher model is used online; PRE therefore adds no online bandwidth or latency. As shown in Table~\ref{tab:cost}, BSAT requires 20.5 h and 36.9 GPU hours. Its wall-clock time is close to that of DOtA, and its GPU cost is lower than that of CoDTS. The modest offline increase over DOtA accompanies substantial AP gains.

\begin{table*}[!t]
\centering
{
\setlength{\tabcolsep}{4.2pt}
\begin{tabular}{lllccl}
\toprule
Method & Stage & Operation & Wall clock & GPUs & GPU hours \\
\midrule
\multirow{6}{*}{BSAT}
& Pseudo-label Recall (PRL) & Train & 5.0 h & 2 & 10.0 \\
& Pseudo-label Recall (PRL) & Inference & 2.4 h & 1 & 2.4 \\
& Refining Pseudo-label (PRE) & Train & 5.0 h & 2 & 10.0 \\
& Refining Pseudo-label (PRE) & Inference & 1.5 h & 1 & 1.5 \\
& Merge & Pseudo-label merge & 0.1 h & CPU & 0.0 \\
& Teacher--Student Model Training (TSM) & Train & 6.5 h & 2 & 13.0 \\
\cmidrule{2-6}
& \multicolumn{2}{l}{Total} & 20.5 h & -- & 36.9 \\
\midrule
\multirow{4}{*}{DOtA}
& Preliminary Label Generation & Train & 5.0 h & 2 & 10.0 \\
& Preliminary Label Generation & Inference & 6.7 h & 1 & 6.7 \\
& Label Refinement filter & Filtering & 2.3 h & CPU & 0.0 \\
& Label-Internal Contrastive Learning & Train & 5.9 h & 2 & 11.8 \\
\cmidrule{2-6}
& \multicolumn{2}{l}{Total} & 19.9 h & -- & 28.5 \\
\midrule
\multirow{3}{*}{CoDTS}
& Backbone Pretrain & Train & 8.5 h & 2 & 17.0 \\
& Warm-Up Stage & Train & 5.6 h & 2 & 11.2 \\
& Refinement Stage & Train & 9.4 h & 2 & 18.8 \\
\cmidrule{2-6}
& \multicolumn{2}{l}{Total} & 23.5 h & -- & 47.0 \\
\bottomrule
\end{tabular}}
\caption{Detailed offline cost on OPV2V. CPU-only filtering or label merging contributes to wall-clock time but not GPU hours.}
\label{tab:cost}
\end{table*}

\subsection{Complete Quantitative Results}

Table~\ref{tab:full_results} extends Table~\ref{tab:main_res} with fully supervised late and early fusion baselines, direct-training and Static Teacher (ST) controls, and intermediate PRL and PRE results. Both tables report AP at IoU thresholds of 0.3, 0.5, and 0.7. We focus here on how pseudo-label quality changes from PRL to PRE under self-supervised and sparse-supervised training.

\textbf{Intermediate Results under Self-Supervision.}
PRL first transforms the sparse metadata-derived labels into substantially stronger predictions through local object learning and late collaboration. Its AP@0.5/AP@0.7 reaches 80.88/54.31 on OPV2V, 66.61/52.23 on V2XSim, and 40.76/18.40 on V2V4Real. PRE then raises these results to 89.82/69.11, 80.12/71.07, and 52.83/27.43, corresponding to gains of 8.94/14.80, 13.51/18.84, and 12.07/9.03, respectively. The consistent improvements validate that PRE effectively enhances pseudo-label quality. In particular, the larger gains at the strict AP@0.7 threshold on OPV2V and V2XSim demonstrate that denser early-collaboration point clouds substantially improve localization and dimension regression, which aligns with our design objective. The smaller high-IoU gain on V2V4Real is expected because it contains only two agents and therefore offers less complementary geometry for early collaboration.

\textbf{Intermediate Results under Sparse Supervision.}
The same stage-wise trend holds when the metadata-derived initial boxes are replaced by sparse manual annotations. From PRL to PRE, AP@0.5/AP@0.7 improves by 5.84/8.40 on OPV2V, 21.96/23.65 on V2XSim, and 4.54/0.99 on V2V4Real. The particularly large V2XSim gains show that PRE is not tied to the self-supervised metadata source; it benefits whenever complementary multi-agent observations provide denser object geometry. Conversely, the modest V2V4Real improvement again reflects its two-agent setting. These results complement the earlier self-versus-sparse analysis: the initial-label distribution determines the starting quality of PRL, while PRE consistently exploits early collaboration to refine the resulting pseudo-labels.

\textbf{Relation between Intermediate and Final Results.}
PRL and PRE are offline pseudo-label-generation models based on late and early collaboration, respectively, whereas the final RMT stage returns to a practical intermediate-collaboration backbone. Their AP values therefore need not increase monotonically into every final row, especially at strict IoU thresholds where the early-collaboration PRE has access to denser raw point clouds. The final comparisons with DOtA \cite{xia2025learning}, sparse-supervised methods \cite{han2023ssc3od,xia2024hinted,han2025codts}, and fully supervised baselines are analyzed in the main paper and are not repeated here.

\begin{table*}[!t]
\centering
{\small
\setlength{\tabcolsep}{4pt}
\renewcommand{\arraystretch}{1.02}
\begin{tabular}{ccc|ccc|ccc|ccc}
\toprule
\multicolumn{3}{c|}{Datasets} & \multicolumn{3}{c|}{OPV2V} & \multicolumn{3}{c|}{V2XSim} & \multicolumn{3}{c}{V2V4Real} \\
Fusion & Label & Method & AP@0.3 & AP@0.5 & AP@0.7 & AP@0.3 & AP@0.5 & AP@0.7 & AP@0.3 & AP@0.5 & AP@0.7 \\
\midrule
\multirow{3}{*}{Late} & F & - & 96.80 & 96.11 & 90.60 & 89.88 & 89.57 & 80.83 & 78.58 & 70.09 & 40.28 \\
& S & Ours (PRL) & 86.78 & 85.99 & 79.17 & 73.66 & 68.70 & 57.45 & 73.43 & 64.54 & 34.69 \\
& N & Ours (PRL) & 82.31 & 80.88 & 54.31 & 68.34 & 66.61 & 52.23 & 52.76 & 40.76 & 18.40 \\
\midrule
\multirow{3}{*}{Early} & F & - & 97.89 & 97.40 & 93.20 & 96.80 & 96.25 & 87.65 & 79.13 & 70.53 & 35.71 \\
& S & Ours (PRE) & 92.18 & 91.83 & 87.57 & 91.43 & 90.66 & 81.10 & 75.67 & 69.08 & 35.68 \\
& N & Ours (PRE) & 90.16 & 89.82 & 69.11 & 80.71 & 80.12 & 71.07 & 61.44 & 52.83 & 27.43 \\
\midrule
\multirow{10}{*}{FCooper} & F & - & 94.15 & 88.27 & 71.05 & 81.82 & 74.06 & 59.91 & 81.36 & 72.31 & 42.14 \\
& S & - & 77.48 & 70.12 & 40.31 & 65.61 & 58.06 & 42.42 & 53.42 & 50.71 & 31.33 \\
& S & ST & 81.21 & 75.44 & 53.10 & 67.48 & 56.10 & 40.37 & 56.11 & 52.81 & 33.75 \\
& S & SSC3OD & 83.94 & 77.89 & 54.79 & 69.12 & 59.46 & 46.25 & 59.65 & 56.05 & 33.27 \\
& S & HINTED & 86.47 & 78.89 & 52.76 & 71.98 & 62.35 & 43.52 & 72.34 & 60.48 & 35.96 \\
& S & CoDTS & 90.10 & 82.27 & 59.24 & 75.20 & 66.08 & 51.70 & \textbf{81.66} & 71.90 & \textbf{41.53} \\
& S & Ours & \textbf{91.29} & \textbf{87.16} & \textbf{71.45} & \textbf{80.95} & \textbf{72.92} & \textbf{58.32} & 81.60 & \textbf{72.26} & 39.72 \\
& N & - & 16.93 & 16.67 & 14.84 & 21.38 & 18.24 & 13.12 & 12.56 & 11.48 & 7.62 \\
& N & DOtA & 61.49 & 56.86 & 28.37 & 60.92 & 54.83 & 37.88 & 61.06 & 52.37 & 27.32 \\
& N & Ours & \textbf{89.71} & \textbf{84.28} & \textbf{51.88} & \textbf{76.90} & \textbf{69.61} & \textbf{51.76} & \textbf{72.64} & \textbf{61.29} & \textbf{31.02} \\
\midrule
\multirow{10}{*}{AttFuse} & F & - & 96.20 & 94.02 & 82.88 & 88.80 & 85.74 & 72.88 & 80.18 & 71.97 & 47.92 \\
& S & - & 82.84 & 81.59 & 66.63 & 71.61 & 69.06 & 55.42 & 58.28 & 54.47 & 31.47 \\
& S & ST & 85.03 & 83.33 & 67.13 & 72.88 & 69.69 & 56.02 & 59.62 & 55.60 & 31.96 \\
& S & SSC3OD & 82.50 & 80.72 & 65.97 & 73.10 & 68.96 & 55.43 & 59.17 & 55.82 & 33.22 \\
& S & HINTED & 87.04 & 82.53 & 58.67 & 73.02 & 68.42 & 52.76 & 70.04 & 58.29 & 33.96 \\
& S & CoDTS & 92.39 & 89.57 & 71.70 & 78.10 & 73.11 & 61.45 & \textbf{80.85} & 69.89 & 35.71 \\
& S & Ours & \textbf{92.54} & \textbf{91.03} & \textbf{81.36} & \textbf{86.61} & \textbf{82.28} & \textbf{67.70} & 79.49 & \textbf{71.72} & \textbf{40.21} \\
& N & - & 15.53 & 14.29 & 10.11 & 20.31 & 19.81 & 17.05 & 10.87 & 10.20 & 5.93 \\
& N & DOtA & 64.68 & 58.57 & 29.61 & 64.07 & 57.28 & 39.69 & 58.72 & 51.58 & 25.86 \\
& N & Ours & \textbf{92.63} & \textbf{90.99} & \textbf{63.43} & \textbf{83.15} & \textbf{80.36} & \textbf{63.74} & \textbf{67.93} & \textbf{58.98} & \textbf{31.76} \\
\midrule
\multirow{10}{*}{V2XViT} & F & - & 97.50 & 95.69 & 86.12 & 90.70 & 88.88 & 78.87 & 76.30 & 67.58 & 41.63 \\
& S & - & 85.75 & 83.66 & 68.42 & 75.85 & 71.46 & 59.02 & 32.70 & 26.14 & 16.72 \\
& S & ST & 87.50 & 85.66 & 72.19 & 84.67 & 82.79 & 69.70 & 49.61 & 43.25 & 22.35 \\
& S & SSC3OD & 87.82 & 85.69 & 71.92 & 86.39 & 84.80 & 71.98 & 55.86 & 47.23 & 24.48 \\
& S & HINTED & 89.67 & 84.59 & 71.24 & 84.22 & 80.68 & 67.41 & 72.26 & 57.45 & 26.88 \\
& S & CoDTS & \textbf{94.36} & 90.72 & 75.38 & 88.49 & 87.22 & 77.07 & \textbf{78.02} & 62.87 & 28.50 \\
& S & Ours & 94.06 & \textbf{93.34} & \textbf{86.31} & \textbf{89.58} & \textbf{89.12} & \textbf{81.15} & 77.90 & \textbf{68.51} & \textbf{32.28} \\
& N & - & 18.46 & 17.89 & 15.46 & 23.64 & 21.74 & 18.60 & 12.87 & 11.76 & 8.82 \\
& N & DOtA & 68.83 & 61.05 & 31.89 & 66.87 & 61.43 & 43.50 & 58.09 & 49.88 & 22.61 \\
& N & Ours & \textbf{93.74} & \textbf{93.11} & \textbf{68.89} & \textbf{83.84} & \textbf{82.74} & \textbf{68.45} & \textbf{66.90} & \textbf{54.87} & \textbf{25.48} \\
\bottomrule
\end{tabular}}
\caption{Performance comparison of different methods under various supervision conditions for collaborative 3D object detection on test sets. In the ``Label'' column, F, S, and N denote fully-supervised, sparse-supervised, and self-supervised settings, respectively. ``-'' indicates direct training without additional strategies. Ours (PRL) and Ours (PRE) represent the intermediate results of our framework.}
\label{tab:full_results}
\end{table*}

\section{Detailed Experimental Protocol}

\textbf{Datasets and Evaluation Metrics.}
OPV2V \cite{xu2022opv2v} and V2XSim \cite{li2022v2x} are based on CARLA \cite{dosovitskiy2017carla}. The OPV2V vehicle-to-vehicle (V2V) dataset contains 6,374 training, 1,980 validation, and 2,170 test frames. We evaluate LiDAR detections within $x\in[-140.8,140.8]$ m, $y\in[-38.4,38.4]$ m, and $z\in[-3,1]$ m. The V2XSim vehicle-to-everything (V2X) dataset contains 8,000 training, 1,000 validation, and 1,000 test frames. Its horizontal evaluation range is $x,y\in[-32,32]$ m. V2V4Real \cite{xu2023v2v4real} contains synchronized real-world data from two vehicles, with 7,105 training, 748 validation, and 1,993 test frames. We use the same evaluation range as for OPV2V. OPV2V and V2XSim contain dynamic collaboration sets with at most five agents, whereas V2V4Real contains two agents.

Following the evaluation code, predicted and ground-truth boxes are projected to bird's-eye-view polygons, denoted by $P$ and $G$. Their intersection over union is
\begin{equation}
\begin{aligned}
\operatorname{IoU}(P,G)
&=\frac{\operatorname{Area}(P\cap G)}
        {\operatorname{Area}(P\cup G)} \\
&=\frac{\operatorname{Area}(P\cap G)}
        {\operatorname{Area}(P)+\operatorname{Area}(G)
        -\operatorname{Area}(P\cap G)}.
\end{aligned}
\end{equation}
For an IoU threshold $\tau$, all predictions are globally sorted by confidence and greedily matched one-to-one to unmatched ground-truth boxes in the same frame. Let $TP_k$ and $FP_k$ denote the cumulative numbers after the first $k$ predictions and let $N_{\mathrm{gt}}$ be the total number of ground-truth boxes.

Precision and recall are
\begin{equation}
\operatorname{Prec}_k=\frac{TP_k}{TP_k+FP_k},
\qquad
\operatorname{Rec}_k=\frac{TP_k}{N_{\mathrm{gt}}}.
\end{equation}

\begin{samepage}
The implementation uses the VOC-2010 all-point interpolated AP,
\begin{equation}
\begin{aligned}
\operatorname{AP}_{\tau}
&=\sum_{k:\,\operatorname{Rec}_k\neq\operatorname{Rec}_{k-1}}
  (\operatorname{Rec}_k-\operatorname{Rec}_{k-1})
  \widetilde{\operatorname{Prec}}_k, \\
\widetilde{\operatorname{Prec}}_k
&=\max_{j\geq k}\operatorname{Prec}_j.
\end{aligned}
\end{equation}
\end{samepage}
We report $\operatorname{AP}_{\tau}$ at $\tau\in\{0.3,0.5,0.7\}$, following standard collaborative-perception evaluation. The three thresholds characterize performance from coarse object discovery to strict localization and dimension accuracy; the stricter AP@0.7 is therefore particularly informative for the self-versus-sparse regression-gap analysis at the beginning of this supplement.

\textbf{Supervision and Comparison Protocol.}
\emph{Fully supervised (F)} uses all manually annotated boxes. \emph{Sparse supervised (S)} follows CoDTS \cite{han2025codts} and retains one annotated box per agent per frame. \emph{Self-supervised (N, no manual labels)} follows DOtA \cite{xia2025learning}: no box is manually annotated, and the ego agent obtains the locations and dimensions shared by non-ego collaborators as initial boxes. For the S variant of BSAT, these metadata-derived boxes are simply replaced by sparse manual boxes; the remaining pipeline is unchanged. We compare FCooper \cite{chen2019f}, AttFuse \cite{xu2022opv2v}, and V2XViT \cite{xu2022v2x} as the intermediate-collaboration backbones. All methods use PointPillars \cite{lang2019pointpillars}. Unless noted, all three datasets use the OPV2V settings below except for range.

\textbf{Voxelization, Anchors, and Communication.}
The point cloud is voxelized with a voxel size of $[0.4,0.4,4]$ m. Each voxel contains at most 32 points, and at most 32,000/70,000 voxels are retained during training/testing. The communication range is 70 m. We use two vehicle anchors with length, width, and height $(3.9,1.6,1.56)$ m and yaw angles $0^{\circ}$ and $90^{\circ}$. Positive and negative anchor IoU thresholds are 0.60 and 0.45, respectively; the NMS threshold is 0.15, and at most 150 boxes are retained per frame. The anchor feature stride is 2 for PRL, PRE, FCooper, and AttFuse and 4 for V2XViT. The PointPillars BEV backbone uses three blocks with layer counts $[3,5,8]$, strides $[2,2,2]$, and channel dimensions $[64,128,256]$, followed by upsampling strides $[1,2,4]$ with 128 output channels per scale.

\textbf{Data Augmentation.}
All stages use random flipping along the $x$ axis, global rotation sampled from $[-\pi/4,\pi/4]$, and global scaling sampled from $[0.95,1.05]$. PRL and PRE additionally apply local scaling in $[0.95,1.05]$. PRL uses GT-Sampling \cite{yan2018second}: sampled vehicles contain at least 10 points, up to 10 vehicles are inserted in one scene, candidate centers are sampled in $x\in[-70,70]$ m and $y\in[-20,20]$ m, and each placement is attempted at most 10 times. RMT applies Agent-level Dropout with $p_a=0.1$ and Point-level Dropout with maximum point-removal ratio $p_p=0.5$.

\newpage
\textbf{Stage-Wise Optimization.}
PRL, PRE, and RMT are each trained for 30 epochs, with evaluation and checkpointing after every epoch. PRL and PRE use batch size 8; the final intermediate models use batch size 2. AdamW \cite{loshchilov2017decoupled} uses $\epsilon=10^{-10}$ and weight decay $10^{-3}$. The learning rate is $5\times10^{-4}$ for PRL and $2\times10^{-3}$ for PRE and RMT; it is multiplied by 0.1 at epochs 10 and 20. The detection-loss weights are $(\alpha_1,\alpha_2,\alpha_3,\alpha_4)=(1,2,0.2,10)$. Focal-loss $\gamma$ is 5 in PRL and 2 elsewhere. PRE is trained using PRL pseudo-labels generated with $\sigma_{ll}=0.35$ on OPV2V and V2V4Real and $\sigma_{ll}=0.40$ on V2XSim. During final pseudo-label construction, the epoch-20 PRL checkpoint supplies complementary high-confidence candidates, and the merged pseudo-label score threshold is 0.30. The merging thresholds $(\sigma_{ll},\sigma_{lh})$ are $(0.35,0.40)$ on OPV2V and V2V4Real and $(0.40,0.45)$ on V2XSim; $\sigma_e=0.30$ on all datasets.

\textbf{Teacher--Student Training.}
The first five RMT epochs train only the student. The teacher is then initialized from the student and updated with exponential moving average decay 0.999. The student is supervised by the merged pseudo-labels and the teacher through the distillation loss described in the main paper. PRL and PRE are used only to produce offline labels, and RMT itself is also trained offline. At inference time, only the final teacher with the selected intermediate-collaboration backbone is retained; no early-collaboration point-cloud transmission or extra late-collaboration detector is introduced online.

\textbf{Software and Hardware.}
Experiments are implemented in OpenCOOD on Ubuntu 22.04.1 LTS with Python 3.10 and NVIDIA RTX 3090 GPUs. The NVIDIA driver reports CUDA compatibility 12.8, while the installed PyTorch binaries use CUDA 11.8: PyTorch 2.1.0+cu118, torchvision 0.16.0+cu118, spconv 2.3.8, and cumm 0.7.11. Other key packages include NumPy 1.26.4, SciPy 1.15.3, Open3D 0.19.0, OpenCV 4.9.0.80, scikit-learn 1.7.2, and PyYAML 6.0.3.

\end{document}